\documentclass{article}

 \usepackage[preprint]{neurips_2026}

\usepackage[utf8]{inputenc} 
\usepackage[T1]{fontenc}    
\usepackage{hyperref}       
\usepackage{url}            
\usepackage{booktabs}       
\usepackage{amsfonts}       
\usepackage{nicefrac}       
\usepackage{microtype}      
\usepackage{xcolor}         

\usepackage{subcaption}
\usepackage{graphicx}
\usepackage{array}
\usepackage{amsmath}
\usepackage{amssymb}
\usepackage{mathtools}
\usepackage{amsthm}
\usepackage{algorithm}
\usepackage{algorithmic}
\usepackage{tabularx}
\usepackage{float}
\usepackage{multirow}
\usepackage{wrapfig}
\usepackage{enumitem}

\newtheorem{proposition}{Proposition}
\newtheorem{theorem}{Theorem}

\newcommand{\method}{\textsc{RCG}}

\newcommand{\E}{\mathbb{E}}
\newcommand{\R}{\mathbb{R}}
\newcommand{\norm}[1]{\left\lVert#1\right\rVert}

\newcommand{\argmax}{\operatorname*{arg\,max}}
\newcommand{\argmin}{\operatorname*{arg\,min}}

\newcommand{\metric}[2]{\ensuremath{#1\,{\scriptstyle\pm}\,#2}}
\newcommand{\bestmetric}[2]{\ensuremath{\mathbf{#1}\,{\scriptstyle\pm}\,#2}}
\newcommand{\appendixref}[1]{Appendix~\ref{#1}}
\graphicspath{{figures/}}

\title{Reward Contrastive Guidance for Test-Time Alignment of Diffusion Models}

\author{
  Daniel Wesego \\
  Department of CS \\
  University of Illinois Chicago \\
  \texttt{dweseg2@uic.edu} \\
  \And
  Nahom Birhan \\
  Department of ECE \\
  Old Dominion University \\
  \texttt{nbirh002@odu.edu}
  \And
  Dereje Shenkut \\
  Department of ECE \\
  Carnegie Mellon University \\
  \texttt{dshenkut@andrew.cmu.edu}
}

\newcommand{\eat}[1]{}

\begin{document}

\maketitle

\begin{abstract}
Test-time search steers diffusion generation toward higher rewards by evaluating candidate transitions and selecting promising ones. Yet the predictions rejected during search remain an unused source of guidance. We introduce reward contrastive guidance (RCG), a method that augments noise trajectory search with guidance from low-reward predictions. RCG extrapolates from the highest-reward clean prediction along its difference from the lowest-reward prediction, turning an existing candidate pool into a guidance direction. RCG achieves higher rewards within the same search budget, without additional model or reward evaluations, reward gradients, or auxiliary models. Our analysis identifies conditions for local reward improvement and connects these gains to terminal reward under explicit approximation assumptions. Experiments with ImageNet and Stable Diffusion demonstrate gains over reproduced $\epsilon$-greedy search: compressibility reward increases by 4.45\% on ImageNet, while brightness and compressibility rewards increase by 6.77\% and 2.1\% on Stable Diffusion. By putting rejected predictions to use, RCG extracts more value from the computation already spent on candidate search.
\end{abstract}

\section{Introduction}
\label{sec:intro}

Diffusion models can be adapted to new generation objectives by changing how they sample while keeping their parameters fixed. A class label or text prompt specifies what to generate, while an external reward can express an additional objective, such as an image property or agreement with an evaluator~\citep{dhariwal2021guided,rombach2022ldm,bansal2023universal}. Test-time scaling allocates additional computation to sampling, including through search over candidate denoising trajectories, to improve alignment with these objectives~\citep{ramesh2025trajectory}.

Guidance methods steer generation by modifying the denoising prediction. Classifier and universal guidance use gradients from a classifier or an external objective~\citep{dhariwal2021guided,bansal2023universal}. Other methods construct a direction by comparing predictions. Classifier-free guidance contrasts conditional and unconditional predictions~\citep{ho2022cfg}, while Autoguidance uses a weaker version of the generator as a reference~\citep{karras2024autoguidance}. These approaches show how a reference prediction can guide sampling, but do not directly address how to construct that reference from candidates already evaluated under a task-specific reward.

Candidate search provides a way to pursue rewards without differentiating through the evaluator~\citep{yang2024diffusiones,ramesh2025trajectory}. In noise trajectory search, candidate transitions are scored using predictions of the clean image, allowing intermediate decisions without completing each trajectory~\citep{ramesh2025trajectory}. Winner selection retains the highest-reward candidate and continues the search from that choice. The remaining predictions help determine which candidate wins, but their differences from the winner are not used to guide the sampling update. Those differences may contain useful information about how the prediction changes between lower- and higher-reward outcomes.

We introduce \textit{RCG} (\underline{R}eward \underline{C}ontrastive \underline{G}uidance) to use this information. RCG takes the lowest-reward clean prediction as a reference and shifts the highest-reward prediction away from it. For predictions $D^{-}$ and $D^{+}$ from the same evaluated pool, the update is
\begin{equation}
 D_s = D^{+} + (s-1)(D^{+}-D^{-}),
 \qquad s>1.
 \label{eq:intro}
\end{equation}

Both predictions come from the same model under the same condition, and their reward ordering determines the reference for the current search round. The scale $s$ controls the extrapolation strength, with $s=1$ recovering winner selection. We implement the update through prediction offsets within the search, preserving its proposal rule and candidate budget without additional denoiser or reward calls.

Extrapolation is useful when the reward increase observed between the two predictions continues beyond the winner. Our analysis characterizes this condition through the reward gap, the distance between predictions, and local reward curvature in Section ~\ref{sec:theory}. Under an idealized Gaussian candidate model with an affine reward, the expected contrast points in a direction of increasing reward. At the trajectory level, we establish sufficient conditions under which local improvements lead to higher final reward, accounting for errors in intermediate reward estimates and in realizing the prediction update through the sampler.

We evaluate RCG on ImageNet class-conditional generation and Stable Diffusion text-to-image generation. On ImageNet, RCG improves compressibility reward by 4.45\% over reproduced $\epsilon$-greedy search at the same denoiser evaluation budget. Transferring the guidance scales from ImageNet to Stable Diffusion improves brightness and compressibility rewards by 6.77\% and 2.1\% over the reproduced baseline. These comparisons examine whether guidance can improve the use of an existing search budget without evaluating more candidates.

Our contributions are:
\begin{itemize}
 \item We introduce a guidance update that reuses the highest and lowest reward predictions from candidate search without additional denoiser or reward evaluations.
 \item We analyze local reward improvement, the expected guidance direction under an idealized candidate model, and sufficient conditions for improvements in final reward.
 \item We evaluate RCG on image-space and latent diffusion models, including comparisons with reproduced $\epsilon$-greedy search and transfer of guidance scales between the two settings.
\end{itemize}

\section{Related Work}
\paragraph{Prediction contrasts for diffusion guidance.}
Classifier guidance steers sampling with a classifier gradient~\citep{dhariwal2021guided}, while classifier-free guidance contrasts conditional and unconditional predictions~\citep{ho2022cfg}. Autoguidance constructs a reference from a smaller or less-trained model solving the same generative task~\citep{karras2024autoguidance}. Self-attention guidance and perturbed-attention guidance obtain references by modifying inputs or attention~\citep{hong2023sag,ahn2024pag}. Across these methods, the reference prediction determines what the guidance direction suppresses. \method\ supplies the reference through reward ranking: a low-reward realization of the current model becomes an online reference under the same condition. Its difference from the winner reflects the external objective rather than a predefined model degradation.

\paragraph{Inference-time search with black-box rewards.}
Noise trajectory search optimizes stochastic sampling decisions by evaluating candidate continuations~\citep{ramesh2025trajectory}. Diffusion-ES uses evolutionary optimization for black-box trajectory objectives~\citep{yang2024diffusiones}. These approaches make rewards accessible without differentiating through the evaluator. Our method retains candidate evaluation but changes how its output is used. The pool supplies a prediction contrast in addition to a winning control, so the resulting update can leave the set of evaluated predictions. The contribution is this reuse of the best--worst contrast within an existing evaluation budget, rather than a new candidate proposal or a larger search tree.

\paragraph{Gradient-free reward guidance.}
Gradient-free classifier guidance uses classifier predictions to change reference conditioning~\citep{shenoy2024gfcg}; Free$^2$Guide uses path-integral control for non-differentiable video rewards~\citep{kim2024freeguide}. Lookahead reward guidance constructs interventions from sampled future predictions and addresses approximation of continuation reward~\citep{kim2026lidar}. These methods establish that gradient-free alignment and guidance from sampled predictions are broader ideas. \method\ studies a specific candidate contrast: the lowest- and highest-reward predictions in the already evaluated pool define a direction, which is accumulated as a prediction offset. Its dependence on an online low-reward reference and its reduction to winner selection distinguish the mechanism analyzed here.

\paragraph{Reward estimation during denoising.}
Universal guidance evaluates objectives on predicted clean samples and propagates gradients through the sampling process~\citep{bansal2023universal}. We also use clean predictions to evaluate intermediate candidates, but require only their reward ordering. The posterior-mean clean estimate is generally not an unbiased estimate of expected terminal reward. This difference matters for nonlinear image evaluators: improving the reward of a current prediction need not improve the reward after subsequent denoising. Our analysis represents the resulting continuation-value error explicitly, alongside the error introduced by realizing a nominal prediction update through a sampling transition.

\section{Method}
\label{sec:method}

\subsection{Preliminaries}
\label{sec:preliminaries}
Let $x_t$ be a diffusion state, $c$ a class label or prompt, and $R(x_0,c)$ the reward of a generated sample. We seek to increase $\E[R(X_0,c)]$ with fixed model parameters. A controlled sampling transition is written
\begin{equation}
 x_{t-1}=\Phi_t(x_t,a;D,c),
 \label{eq:transition}
\end{equation}
where $a$ specifies the stochastic control and $D$ is the clean predictor used by the transition.

For Gaussian corruption $x_t=\alpha_t x_0+\sigma_t\epsilon$, with $\alpha_t,\sigma_t>0$, the exact score gives the posterior mean through Tweedie's formula \citep{efron2011tweedie}:
\begin{equation}
 \E[X_0\mid x_t=x,c]
 =\frac{x+\sigma_t^2\nabla_x\log p_t(x\mid c)}{\alpha_t}.
 \label{eq:tweedie}
\end{equation}
A pretrained denoiser provides an approximation to the posterior mean, denoted $D_\theta(x,t,c)$. We evaluate each candidate through its clean prediction, decoding first for a latent model. Below, $R$ includes this fixed decoding and preprocessing.

Our implementation follows the $\epsilon$-greedy candidate search of \citet{ramesh2025trajectory}. At each denoising step, the search compares $N$ candidate controls in each of $K$ rounds and uses the winner as the next pivot. RCG keeps this proposal mechanism and changes the predictor between rounds.

The intermediate reward is a proxy. Even with an exact posterior mean,
$ R(\E[X_0\mid x_t,c],c)\neq\E[R(X_0,c)\mid x_t,c] $
in general. Moreover, continuation under a modified sampling policy need not follow the original model posterior. A higher reward for the current clean prediction does not by itself guarantee a higher expected reward for the final generated sample, because subsequent denoising can change the outcome. Theorem~\ref{thm:trajectory} states conditions under which the intermediate improvement carries through to the final sample.

\subsection{Reward Contrastive Guidance}
\label{sec:rcg_method}

A candidate comparison reveals more than which proposal to retain. It also reveals how the model's prediction changes between outcomes that the reward prefers and rejects. Winner selection uses the first piece of information. \method\ uses both: the winner remains the reference for the transition, while the rejected prediction supplies a direction for improving it.

Consider any pool of candidate clean predictions $\{D_i\}_{i=1}^N$ evaluated under the same condition $c$. Let
$i^-\in\argmin_i R(D_i,c)$, and $ i^+\in\argmax_i R(D_i,c)$, and $D^-=D_{i^-}$, and $D^+=D_{i^+}$.
Their difference $v=D^+-D^-$ points from the least preferred prediction toward the most preferred one. We extend that observed change beyond the winner:
\begin{equation}
 D_s=D^-+s(D^+-D^-)=D^++\eta v,
 \quad \eta=s-1>0.
 \label{eq:guided}
\end{equation}
The reward supplies the ordering; the predictions supply the vector. Consequently, the construction needs neither reward derivatives nor a second generator. Strictly increasing transformations of the reward leave it unchanged. The low-reward reference is also adaptive: changing the objective can change which prediction acts as the reference within the same pool. This use of a weaker reference connects to Autoguidance~\citep{karras2024autoguidance}. Here, weakness is defined by the current reward comparison rather than by training a weaker model. The contrast measures a finite change associated with higher reward, without requiring it to equal a reward gradient. Whether that trend continues beyond the winner depends on reward curvature and the displacement between the extrema, which we analyze in Section~\ref{sec:theory}.

At a fixed model input, adding a clean-prediction offset
$o$ is equivalent to the score correction
\begin{equation}
q_\theta^g(x,t,c)
=
q_\theta(x,t,c)+\frac{\alpha_t}{\sigma_t^2}o.
\label{eq:score}
\end{equation}
For a single contrastive update,
$o=(s-1)(D^+-D^-)$. In the iterative search below,
$o$ is the accumulated offset. The conversion uses the
noise level of the model evaluation at which the offset
is applied. It expresses the same prediction correction
in score coordinates.

\subsection{Iterative Integration into Noise Search}
At the start of a denoising step, set $o^{(0)}=0$ and initialize the pivot $a^{(0)}$ using the base search. Round $k$ evaluates candidates with the current corrected predictor $D_\theta+o^{(k)}$. After selecting the extrema, update
\begin{equation}
 \begin{split}
 o^{(k+1)}&=o^{(k)}+(s-1)(D_k^+-D_k^-),\\
 a^{(k+1)}&=a_{i_k^+}^{(k)}.
 \end{split}
 \label{eq:offset}
\end{equation}
The transition uses the final offset and pivot:
\begin{equation}
 x_{t-1}=\Phi_t(x_t,a^{(K)};D_\theta+o^{(K)},c).
 \label{eq:advance}
\end{equation}

Within each denoising step, $x_t$ remains fixed while the search updates two quantities: the noise pivot $a^{(k)}$ and the prediction offset $o^{(k)}$. The pivot determines where local noise proposals are drawn, while the offset modifies the clean predictor used to evaluate those proposals and perform the final transition. Thus, both the selected noise and the corrected prediction influence $x_{t-1}$. The offset acts on the model output; it does not change the model parameters. The offset is reset at the next denoising step. Thus, for $K>1$, the intervention is a sum of contrasts from evolving pools, not an extrapolation of the final pool alone.

\begin{algorithm}[!ht]
\caption{RCG within iterative candidate search}
\label{alg:rcg}
\begin{algorithmic}[1]
\REQUIRE Initial state $x_T$, condition $c$, predictor $D_\theta$, reward $R$, base proposal rule, $N$ candidates, $K$ rounds, scale $s\geq1$
\FOR{$t=T,T-1,\ldots,1$}
    \STATE Initialize noise pivot $a$ using the base search; set $o\leftarrow0$.
    \FOR{$k=0,\ldots,K-1$}
        \STATE Draw $a_1,\ldots,a_N$ using the base proposal rule, including its exploration branch.
        \FOR{$i=1,\ldots,N$}
            \STATE Evaluate clean prediction $D_i$ for candidate $a_i$ with the current offset $o$.
            \STATE $r_i\leftarrow R(D_i,c)$.
        \ENDFOR
        \STATE $i^+\leftarrow \argmax_i r_i$, $i^-\leftarrow \argmin_i r_i$; 
        \STATE $o\leftarrow o+(s-1)(D_{i^+}-D_{i^-})$.
        \STATE $a\leftarrow a_{i^+}$.
    \ENDFOR
    \STATE $x_{t-1}\leftarrow\Phi_t(x_t,a;D_\theta+o,c)$.
\ENDFOR
\STATE \textbf{return} $x_0$.
\end{algorithmic}
\end{algorithm}

The order of these operations matters. All candidates in round $k$ are evaluated with the same current offset $o^{(k)}$. Their rewards determine both the next pivot and the contrast added to that offset. The resulting $o^{(k+1)}$ is then used in the next round, or in the final transition after the last round. This lets each comparison contribute in two ways: the winner locates a promising noise proposal, while its difference from the lowest-reward prediction supplies a direction for changing the clean estimate. The exploration branch of the base search remains active, so subsequent candidates need not stay near the current pivot.

The contrast is recomputed after each round because the current offset can change candidate predictions and their reward ordering. Resetting the offset at the next denoising step makes the correction specific to the current state and noise level. Its effect still carries forward through the updated state $x_{t-1}$, from which the next search begins. In this way, RCG accumulates information within a step while adapting the correction throughout the denoising trajectory.

Algorithm~\ref{alg:rcg} gives the single-offset form of the iterative update. Candidate evaluation includes the solver-specific application of the current offset. For Heun sampling, each prediction stage has its own offset, updated using the same reward-selected indices; see the Appendix for detailed implementation setup.

RCG is applicable to searches that expose candidate clean predictions and allow corrections to the predictor used for the transition. We evaluate it with $\epsilon$-greedy search. At $s=1$, it recovers that baseline when proposal generation, tie breaking, and random-number consumption are preserved. For $s>1$, subsequent pivots and states can differ, even under the same random seeds.

\paragraph{Computation.}
The extrema are available from the candidate evaluations. RCG only adds arithmetic and storage for the offsets updated each round. It adds no denoiser or reward evaluations compared with the base schedule. Our experiments show that this reuse of candidate predictions yields reward gains at equal NFE.

\subsection{Analysis}
\label{sec:theory}
The analysis separates three levels: reward improvement of a nominal clean update, the expected direction induced by ranking, and its effect on a complete trajectory. The distinction is essential because the algorithm ranks clean proxies and then realizes their contrast through subsequent sampling transitions. Proofs are in \appendixref{app:proofs}.

\paragraph{Local reward gain.}
Let $u^-,u^+\in\R^d$ be the selected clean representations, $v=u^+-u^-$, and $\Delta=f(u^+)-f(u^-)\geq0$ for a differentiable reward surrogate $f$. Let $\eta=s-1\geq 0$ and $u_s=u^++\eta v$.
\begin{proposition}[Improvement beyond the winner]
\label{prop:local}
If $\nabla f$ is $L$-Lipschitz on a convex region containing the segment from $u^-$ to $u_s$, then
\begin{equation}
 f(u_s)-f(u^+)\geq
 \eta\Delta-\frac L2\eta(1+\eta)\norm{v}^2.
 \label{eq:localbound}
\end{equation}
For $L>0$ and $v\ne0$, the bound is positive when $1<s<2\Delta/(L\norm{v}^2)$. For affine $f$, the gain is exactly $(s-1)\Delta$.
\end{proposition}
The observed gap supplies the useful directional term; curvature limits how far that information remains predictive. In particular, the ratio $\Delta/\norm{v}^2$ measures the reward increase relative to the displacement between extrema. A large separation is not automatically favorable: if its reward gap is small, extrapolation may leave the locally improving region. This motivates scale calibration rather than unbounded amplification.

\begin{proposition}[Expected contrast under Gaussian candidates]
\label{prop:gaussian}
Let $U_i=\mu+\tau Z_i$, where $Z_i$ are independent $\mathcal N(0,I_d)$ variables, $\tau>0$, and $N\geq2$. Rank candidates by $f(u)=a^\top u+b$, with $a\neq0$, and let $U^+$ and $U^-$ denote the extrema. For $m_N=\E[\max_{i\leq N}G_i]$, with independent standard Gaussian $G_i$,
\begin{align}
 \E[U^+-U^-]&=2\tau m_N\frac a{\norm{a}},\label{eq:direction}\\
 \E[f(U_s)-f(U^+)]&=2(s-1)\tau m_N\norm{a},\label{eq:gaing}
\end{align}
where $U_s=U^++(s-1)(U^+-U^-)$.
\end{proposition}

The mean contrast aligns with the reward gradient because ranking selects extremes along $a$, while orthogonal components remain centered. Gaussianity gives the exact mean direction; for any candidate pool, affine reward already satisfies $f(U_s)-f(U^+)=(s-1)[f(U^+)-f(U^-)]$. The result does not account for nonlinear rewards, correlated proposals, or the variance of an individual contrast.

\paragraph{From proxy improvement to terminal reward.}
We use a finite-horizon performance-difference argument~\citep{Kakade2002ApproximatelyOA}. To avoid confusing reverse diffusion time with decision order, index decisions by $j = 0, \dots, H-1$, and let $J(\pi) = \E_{\pi}[R(X_0, c)]$ denote the expected terminal reward of policy $\pi$. Here, a control represents the full transition intervention, including any prediction offset. Let $Q_j^b(x,u)$ be the expected terminal reward after applying control $u$ followed by baseline policy $\pi_b$, and let $f_j(x,u)$ be the intermediate proxy. We distinguish three controls: the baseline control $u_b$, the nominal guided control $u_g$ (corresponding to the idealized clean-prediction update $D_s$), and the implemented guided control $\tilde{u}_g$ (realized through the actual transition $\Phi_t$ with offset $o$).

\begin{theorem}[Conditional terminal-reward bound]
\label{thm:trajectory}
Consider two policies of a finite-horizon Markov sampler with a common initial distribution and integrable terminal rewards. At state $x$, draw a context $C$ from a shared law $\nu_j(\cdot\mid x)$; the two policies choose their controls as functions of $(x,C)$. At each guided state and context, suppose
\begin{align}
 |Q_j^b(x,u)-f_j(x,u)|&\leq\delta_j
 &&\text{for }u\in\{u_b,\widetilde u_g\},\nonumber\\
 f_j(x,u_g)-f_j(x,u_b)&\geq\rho_j(x,C),\nonumber\\
 |f_j(x,\widetilde u_g)-f_j(x,u_g)|&\leq\varepsilon_j.\nonumber
\end{align}
Then, writing $d_j^g$ for the guided state distribution,
\begin{equation}
 J(\pi_g)-J(\pi_b)\geq
 \sum_{j=0}^{H-1}\E_{x\sim d_j^g,\,C\sim\nu_j(\cdot\mid x)}
 [\rho_j(x,C)-2\delta_j-\varepsilon_j].
 \label{eq:terminal}
\end{equation}
\end{theorem}

Here $\delta_j$ bounds the mismatch between the intermediate proxy and true continuation value, while $\varepsilon_j$ bounds the loss from realizing the nominal update through the sampling transition. When the nominal clean update matches the control comparison, Proposition~\ref{prop:local} directly supplies the per-step gain $\rho_j$. In an iterative search, the shared context $C$ captures the underlying random draws without requiring identical candidate pools. Intuitively, the bound does not require the intermediate proxy to be exact at every step: as long as the cumulative proxy gains across the trajectory outweigh the penalties from proxy mismatch ($2\delta_j$) and transition realization ($\varepsilon_j$), the final generated sample is guaranteed to achieve higher expected terminal reward.

\section{Experiments}
\label{sec:experiments}
We evaluate whether converting selection into guidance improves the use of a fixed candidate budget. ImageNet provides a controlled comparison with reproduced sampling methods. Stable Diffusion tests the same contrastive intervention in text-to-image generation, with guidance scales transferred from the first benchmark. 

\begin{table*}[t]
\centering\small
\caption{ImageNet-$64\times64$ reward optimization. Values are mean $\pm$ sample SD of three repetition means, each averaged over 36 labels. Higher is better. NFE counts evaluated denoiser samples per image; MCTS uses an approximate measured mean. Bold identifies the largest reproduced mean, not statistical significance.}
\label{tab:imagenet}
\begin{tabular}{lrrrr}
\toprule
Method & Brightness & Compressibility & Classifier & NFE\\
\midrule
Naive & $0.4992\pm0.0343$ & $0.3546\pm0.0069$ & $0.3216\pm0.0316$ & 35\\
Best-of-4 & $0.5936\pm0.0277$ & $0.4474\pm0.0170$ & $0.6761\pm0.0522$ & 140\\
Beam search & $0.8410\pm0.0197$ & $0.6063\pm0.0164$ & $0.8725\pm0.0516$ & 280\\
MCTS & $0.7554\pm0.0196$ & $0.5053\pm0.0161$ & $0.9207\pm0.0083$ & $2{,}881$\\
Zero-order & $0.9072\pm0.0233$ & $0.3557\pm0.0126$ & $0.7864\pm0.0323$ & $2{,}835$\\
$\epsilon$-greedy & $0.9948\pm0.0032$ & $0.7059\pm0.0015$ & $0.9715\pm0.0089$ & $2{,}835$\\
RCG & $\mathbf{0.9999}\pm0.00001$ & $\mathbf{0.7373}\pm0.0028$ & $\mathbf{0.9855}\pm0.0147$ & $2{,}835$\\
\bottomrule
\end{tabular}
\end{table*}

We evaluate RCG as an addition to the noise trajectory search framework of \citet{ramesh2025trajectory}. We retain its benchmark tasks, reward types, and baseline families so that the comparison addresses the value of the prediction correction. The main controlled comparison is RCG versus reproduced $\epsilon$-greedy search on ImageNet and Stable Diffusion.

\subsection{Setup and Rewards}
We use the pretrained ImageNet-$64\times64$ EDM model \citep{karras2022edm} and Stable Diffusion v1.5 at $512\times512$ resolution \citep{rombach2022ldm}. ImageNet generation is conditioned on class labels; Stable Diffusion uses text prompts. Each reward is optimized in a separate run. The generators remain fixed. We adapt the three rewards from~\citet{ramesh2025trajectory} for comparison.

\paragraph{Brightness.}
Brightness measures average perceived luminance. For RGB pixels scaled to $[0,1]$, the benchmark uses the spatial mean of $0.2126R+0.7152G+0.0722B$. A larger score means a brighter image.

\paragraph{Compressibility.}
This reward favors images that occupy fewer bytes when JPEG-encoded with fixed settings. We retain the benchmark evaluator and its score normalization. Smooth backgrounds and reduced texture can improve the score, so a gain should be interpreted as better compression rather than better visual detail. 

\paragraph{Class consistency and text alignment.}
For ImageNet, the reward is the probability a pretrained classifier assigns to the conditioning class. This measures the classifier's confidence, not classification accuracy across generated samples. For Stable Diffusion, the reward is cosine similarity between CLIP image and prompt embeddings \citep{radford2021clip}. CLIP measures one aspect of semantic alignment; it does not directly measure perceptual quality or human preference.

\paragraph{Search settings and compute.}
RCG and $\epsilon$-greedy use $N=4$ candidates and $K=20$ rounds. ImageNet comparisons also include naive sampling, best-of-four complete trajectories, beam search, MCTS, and zero-order local search. RCG and $\epsilon$-greedy each use $2{,}835$ denoiser evaluations per ImageNet image. Other methods use the budgets in Table~\ref{tab:imagenet} adopted from ~\citet{ramesh2025trajectory}. Appendix~\ref{app:implementation} specifies the sampling configuration.

\paragraph{Evaluation protocol.}
The main evaluation uses 36 conditions and three noise repetitions. For our repeated evaluations, each reported mean averages the three repetition means, and the error bar is their sample standard deviation. Each repetition mean averages over the 36 conditions. Reproduced ImageNet methods share the label and seed schedule. The RCG runs use scales $s=1.15$ for brightness, $s=1.10$ for compressibility, and $s=1.15$ for classifier and CLIP rewards. Table~\ref{tab:scale-ablation} reports a sensitivity analysis on different scales. Guidance scales were selected separately for each reward on 18 validation conditions disjoint from the test set and fixed before test evaluation. Stable Diffusion uses the corresponding ImageNet scales, with the classifier-selected scale transferred to CLIP.

\subsection{ImageNet Results}
Table~\ref{tab:imagenet} shows higher mean reward for RCG than for the reproduced $\epsilon$-greedy baseline on all three objectives. Compressibility increases from $0.7059$ to $0.7373$, an absolute gain of $0.0314$ (4.45\% relative). Classifier reward increases from $0.9715$ to $0.9855$. These improvements use the same candidate count, search rounds, and denoiser evaluations as the baseline. 

Brightness rises from $0.9948$ to $0.9999$, approaching its maximum despite the already high reward achieved by $\epsilon$-greedy search. RCG can produce nearly white images under this objective, showing that stronger brightness optimization can come at the expense of conditional content. This highlights the importance of choosing rewards that reflect both sample quality and adherence to the conditioning input. Overall, the ImageNet results show higher mean rewards than our reproduced baseline at the same NFE.

The comparison with $\epsilon$-greedy isolates the benefit of modifying the prediction within an existing search budget. RCG retains the proposal mechanism, candidate count, and search rounds, but uses the rejected prediction to correct the denoising update. The resulting trajectories can differ because guidance changes subsequent states and search pivots. Equal NFE therefore compares the two methods at the same evaluation budget, rather than on identical candidate predictions throughout sampling.

\begin{figure*}[!t]
 \centering
 \includegraphics[width=\textwidth]{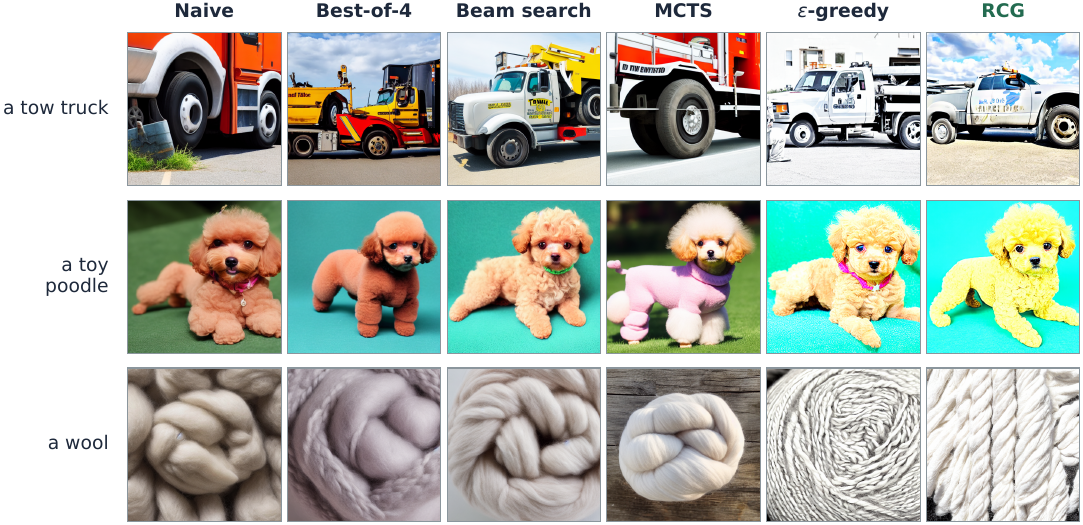}
 \caption{\textbf{Brightness optimization in Stable Diffusion.} Selected prompts compare naive sampling, best-of-4, beam search, MCTS, $\epsilon$-greedy, and \method. Each row uses the same prompt and per-prompt seed schedule across methods. All search and guidance methods optimize brightness; their NFE budgets differ except $\epsilon$-greedy and RCG which use the same NFE. Images are original saved outputs. These illustrative examples complement the quantitative evaluations. }
 \label{fig:samples}
\end{figure*}

\begin{table*}[!t]
\centering
\caption{Stable Diffusion v1.5 rewards. The upper block contains published reference values from \citet{ramesh2025trajectory}; rounded $0.00$ error bars do not imply zero variability. The lower block compares reproduced $\epsilon$-greedy search with RCG on the same prompts and seeds. Our error bars summarize three repetition means over 36 separate samples. }
\label{tab:sd}
\begin{tabular}{lrrr}
\toprule
Method & Brightness $\uparrow$ & Compressibility $\uparrow$ & CLIP $\uparrow$ \\
\midrule
Naive & \metric{0.4800}{0.02} & \metric{0.6314}{0.03} & \metric{0.2457}{0.00} \\
Best-of-4 & \metric{0.5160}{0.04} & \metric{0.6847}{0.02} & \metric{0.2673}{0.00} \\
Beam search & \metric{0.4981}{0.01} & \metric{0.7014}{0.01} & \metric{0.2682}{0.00} \\
MCTS & \metric{0.6077}{0.03} & \metric{0.7322}{0.02} & \metric{0.2885}{0.01} \\
Zero-order & \metric{0.5764}{0.02} & \metric{0.7281}{0.06} & \metric{0.2689}{0.02} \\
\midrule
$\epsilon$-greedy & \metric{0.7874}{0.01} & \metric{0.8605}{0.002} & \metric{0.2946}{0.001} \\
\method\ & \bestmetric{0.8407}{0.0047} & \bestmetric{0.8786}{0.0107} & \bestmetric{0.2947} {0.0014} \\
\bottomrule
\end{tabular}
\end{table*}

\subsection{Stable Diffusion Results}
Table~\ref{tab:sd} reports the available Stable Diffusion measurements. Relative to the reproduced $\epsilon$-greedy row, RCG raises brightness from $0.7874$ to $0.8407$ and compressibility from $0.8605$ to $0.8786$. The absolute differences are $0.0533$ and $0.0181$, respectively. CLIP similarity changes from $0.2946$ to $0.2947$, a difference too small to support a substantive improvement from these summaries. The evidence for transfer is therefore strongest for the two image-property rewards.

The $\epsilon$-greedy baseline was reproduced on the same prompts and seeds as RCG, making the lower block the controlled comparison. The first five baseline rows are external reference values from \citet{ramesh2025trajectory}; their error bars retain the source's rounding and uncertainty convention. They provide context, but cannot be treated as matched runs or used for a significance comparison with our three-repetition summaries. The values in this table do not support a claim of improved prompt alignment across all methods or protocols.

Figure~\ref{fig:samples} shows generated samples from Stable Diffusion using different reward alignment methods. The examples compare how different sampling strategies express the brightness objective through illumination, backgrounds, and visible detail. Together with the aggregate brightness results in Table~\ref{tab:sd}, they show how the contrastive update influences the generated images.

\input\begin{table*}[!]
\centering
\caption{ImageNet scale sensitivity on the same test conditions as Table~\ref{tab:imagenet}. Uncertainty is the sample standard deviation of three repetition means. 
}
\label{tab:scale-ablation}
\begin{tabular}{lrrr}
\toprule
Scale & Brightness & Compressibility & Classifier \\
\midrule
1.00 & \metric{0.9948} {0.0032} & \metric{0.7059} {0.0015} & \metric{0.9715} {0.0089} \\
1.05 & \metric{0.9999}{0.0003} & \metric{0.7273}{0.0049} & \metric{0.9811}{0.0181} \\
1.10 & \metric{0.9999}{0.00001} & \metric{0.7373}{0.0028} & \metric{0.9972}{0.0017} \\
1.15 & \metric{0.9999}{0.00001} & \metric{0.7303}{0.0089} & \metric{0.9855}{0.0147} \\
1.20 & \metric{0.9999}{0.000004} & \metric{0.7287}{0.0055} & \metric{0.9988}{0.0007} \\
1.50 & $0.9999 \pm 0.00001$ & $0.7224 \pm 0.0285$ & $0.9751 \pm 0.0150$ \\
2.00 & $0.9999 \pm 0.00001$ & $0.7465 \pm 0.0149$ & $0.9066 \pm 0.0200$ \\
5.00 & $0.9956 \pm 0.0021$ & $0.7151 \pm 0.0201$ & $0.0875 \pm 0.0046$ \\
10.00 & $0.7302 \pm 0.0269$ & $0.2423 \pm 0.0538$ & $0.0009 \pm 0.0006$ \\
\bottomrule
\end{tabular}
\end{table*}

\subsection{Ablations}
\label{sec:ablation}

\paragraph{Scale sensitivity.} 
The scale isolates the strength of extrapolation from the amount of candidate computation. At $s=1$, the contrast contributes no offset and the method reduces to winner selection. Increasing $s$ changes the prediction intervention while preserving the candidate budget. This makes a scale sweep a direct control for the contribution of guidance.

Table ~\ref{tab:scale-ablation} conducts a matched-protocol test sweep at $s\in\{1,1.05,1.10,1.15,1.2,1.5,2.0,5.0,10.0\}$, with the same conditions, repetitions, and proposal parameters for every row. The three objectives show different responses to guidance. Within the moderate regime ($s \in [1.05, 1.20]$), brightness reaches $0.9999$ at the reported precision, compressibility peaks at $s = 1.10$ ($0.7373$), and classifier reward exceeds the $s = 1.00$ baseline across all tested scales with its highest mean at $s = 1.20$ ($0.9988$). Extending the sweep to larger scales ($s \in \{1.5, 2.0, 5.0, 10.0\}$) confirms Proposition~\ref{prop:local}'s curvature limit: classifier confidence collapses at $s = 5.0$ ($0.0875$), and all three objectives degrade sharply by $s = 10.0$, reinforcing the need for validation-based scale selection.

\begin{table}[!h]
\centering\small
\caption{ImageNet-$64\times 64$ comparison against NFE-matched and reward-matched Best-of-$N$.}
\label{tab:bon_ablation}
\begin{tabular}{lccccc}
\toprule
Method & NFE & Reward calls & Brightness & Compressibility & Classifier \\
\midrule
Best-of-81 (NFE-matched) & 2,835 & 81 & 0.8277 & 0.5689 & 0.9863 \\
Best-of-1,441 (reward-matched) & 50,435 & 1,441 & 0.9160 & 0.6462 & \textbf{0.9987} \\
\method\ (original setting) & 2,835 & 1,441 & \textbf{0.9999} & \textbf{0.7373} & 0.9855 \\
\bottomrule
\end{tabular}
\end{table}

\paragraph{Resource-matched Best-of-$N$ and runtime.}
To compare \method\ against parallel trajectory sampling under matched budgets, Table~\ref{tab:bon_ablation} evaluates NFE-matched Best-of-81 ($2{,}835$ NFE, $81$ reward calls) and reward-matched Best-of-1,441 ($50{,}435$ NFE, $1{,}441$ reward calls) on the same ImageNet test protocol. \method\ outperforms even reward-matched Best-of-1,441 on brightness and compressibility while using $17.8\times$ fewer NFEs, whereas Best-of-1,441 slightly leads on classifier confidence where high-reward samples are already dense under the base model. In isolated GPU benchmarks, \method\ adds $\le 1\%$ latency overhead over $\epsilon$-greedy ($27.29$--$33.07$\,s, $1.47$--$1.73$\,GB peak memory) and beats Best-of-1,441 ($165.88$--$168.65$\,s, $17.72$--$17.99$\,GB) at over $5\times$ lower latency, while batched Best-of-81 is faster ($9.36$--$9.51$\,s, $6.43$--$6.70$\,GB) due to full trajectory parallelism.

\paragraph{Choice of negative reference.}
To isolate the benefit of the lowest-reward reference from alternative baselines that frequently overlap in small pools, we evaluate $N = 8, K = 10$ on ImageNet (preserving $NK = 80$ and $2{,}835$ NFE) with fixed per-reward scales. Using the worst candidate achieves $0.7484 \pm 0.0068$ compressibility and $0.9966 \pm 0.0016$ classifier confidence, outperforming both a random non-winner ($0.7344 \pm 0.0050$ / $0.9919 \pm 0.0047$) and the candidate closest to the pool mean reward ($0.7268 \pm 0.0091$ / $0.9732 \pm 0.0121$). The best--worst contrast leads across all three ImageNet objectives in all $3/3$ repetition means.

\section{Conclusion and Discussion}
We introduced reward contrastive guidance (RCG), which turns low-reward predictions into references for guiding diffusion sampling beyond winner selection. RCG reuses the candidate pool of search algorithms, achieving reward gains without additional model or reward evaluations. It requires no retraining, reward gradients, or auxiliary models, and selects its reference online according to the current objective. The prediction-offset formulation supports both image-space and latent-space sampling and recovers the underlying search method when guidance is disabled. Experiments show higher mean rewards across all three ImageNet objectives at equal NFE, together with brightness and compressibility gains on Stable Diffusion using transferred guidance scales. Our analysis characterizes the balance between reward gain and curvature, explains the expected guidance direction under Gaussian candidates, and gives sufficient conditions for terminal reward improvement. Together, these results demonstrate how predictions already evaluated during search can contribute to the denoising update and make more effective use of the existing sampling budget.

\paragraph{Limitations.} The experiments evaluate reward optimization on two fixed generators and a small set of conditions. Brightness and compressibility can favor loss of content, while classifier and CLIP scores cover only part of conditional image quality. The results do not establish improvements in human preference, diversity, or perceptual fidelity. Finally, the terminal-reward bound requires proxy and implementation errors that have not been measured for these experiments.

\bibliography{bibliography}

@inproceedings{dhariwal2021guided,
  title={Diffusion Models Beat {GANs} on Image Synthesis},
  author={Dhariwal, Prafulla and Nichol, Alex},
  booktitle={Advances in Neural Information Processing Systems},
  volume={34}, pages={8780--8794}, year={2021}
}

@inproceedings{yeh2025training,
  title={Training-free diffusion model alignment with sampling demons},
  author={Yeh, Po-Hung and Lee, Kuang-Huei and Chen, Jun-Cheng},
  booktitle={International Conference on Learning Representations},
  volume={2025},
  pages={95708--95744},
  year={2025}
}

@inproceedings{ho2022cfg,
  title={Classifier-Free Diffusion Guidance},
  author={Ho, Jonathan and Salimans, Tim},
  booktitle={NeurIPS Workshop on Deep Generative Models and Downstream Applications},
  year={2021}, note={arXiv:2207.12598, 2022},
  url={https://arxiv.org/abs/2207.12598}
}

@inproceedings{karras2022edm,
  title={Elucidating the Design Space of Diffusion-Based Generative Models},
  author={Karras, Tero and Aittala, Miika and Aila, Timo and Laine, Samuli},
  booktitle={Advances in Neural Information Processing Systems},
  volume={35}, pages={26565--26577}, year={2022}
}

@inproceedings{karras2024autoguidance,
  title={Guiding a Diffusion Model with a Bad Version of Itself},
  author={Karras, Tero and Aittala, Miika and Kynk{\"a}{\"a}nniemi, Tuomas and Lehtinen, Jaakko and Aila, Timo and Laine, Samuli},
  booktitle={Advances in Neural Information Processing Systems},
  volume={37}, year={2024},
  url={https://arxiv.org/abs/2406.02507}
}

@article{efron2011tweedie,
  title={Tweedie’s formula and selection bias},
  author={Efron, Bradley},
  journal={Journal of the American Statistical Association},
  volume={106},
  number={496},
  pages={1602--1614},
  year={2011},
  publisher={Taylor \& Francis}
}

@inproceedings{Kakade2002ApproximatelyOA,
  title={Approximately Optimal Approximate Reinforcement Learning},
  author={Sham M. Kakade and John Langford},
  booktitle={International Conference on Machine Learning},
  year={2002},
  url={https://api.semanticscholar.org/CorpusID:31442909}
}

@inproceedings{ramesh2025trajectory,
  title={Test-Time Scaling of Diffusion Models via Noise Trajectory Search},
  author={Ramesh, Vignav and Mardani, Morteza},
  booktitle={Advances in Neural Information Processing Systems},
  volume={38}, year={2025},
  url={https://arxiv.org/abs/2506.03164},
  note={Experimental reference: arXiv version 2}
}

@inproceedings{song2021ddim,
  title={Denoising Diffusion Implicit Models},
  author={Song, Jiaming and Meng, Chenlin and Ermon, Stefano},
  booktitle={International Conference on Learning Representations}, year={2021}
}

@inproceedings{rombach2022ldm,
  title={High-Resolution Image Synthesis with Latent Diffusion Models},
  author={Rombach, Robin and Blattmann, Andreas and Lorenz, Dominik and Esser, Patrick and Ommer, Bj{\"o}rn},
  booktitle={Proceedings of the IEEE/CVF Conference on Computer Vision and Pattern Recognition},
  pages={10684--10695}, year={2022}
}

@inproceedings{hong2023sag,
  title={Improving Sample Quality of Diffusion Models Using Self-Attention Guidance},
  author={Hong, Susung and Lee, Gyuseong and Jang, Wooseok and Kim, Seungryong},
  booktitle={Proceedings of the IEEE/CVF International Conference on Computer Vision},
  year={2023}
}

@inproceedings{ahn2024pag,
  title={Self-Rectifying Diffusion Sampling with Perturbed-Attention Guidance},
  author={Ahn, Donghoon and Cho, Hyoungwon and Min, Jaewon and Jang, Wooseok and Kim, Jungwoo and Kim, SeonHwa and Park, Hyun Hee and Jin, Kyong Hwan and Kim, Seungryong},
  booktitle={European Conference on Computer Vision}, year={2024}
}

@inproceedings{bansal2023universal,
  title={Universal Guidance for Diffusion Models},
  author={Bansal, Arpit and Chu, Hong-Min and Schwarzschild, Avi and Sengupta, Soumyadip and Goldblum, Micah and Geiping, Jonas and Goldstein, Tom},
  booktitle={Proceedings of the IEEE/CVF Conference on Computer Vision and Pattern Recognition Workshops},
  year={2023}
}

@inproceedings{yang2024diffusiones,
  title={Diffusion-{ES}: Gradient-Free Planning with Diffusion for Autonomous and Instruction-Guided Driving},
  author={Yang, Brian and Su, Huangyuan and Gkanatsios, Nikolaos and Ke, Tsung-Wei and Jain, Ayush and Schneider, Jeff and Fragkiadaki, Katerina},
  booktitle={Proceedings of the IEEE/CVF Conference on Computer Vision and Pattern Recognition},
  year={2024}
}

@misc{shenoy2024gfcg,
  title={Gradient-Free Classifier Guidance for Diffusion Model Sampling},
  author={Shenoy, Rahul and Pan, Zhihong and Balakrishnan, Kaushik and Cheng, Qisen and Jeon, Yongmoon and Yang, Heejune and Kim, Jaewon},
  year={2024}, note={arXiv:2411.15393}, url={https://arxiv.org/abs/2411.15393}
}

@misc{kim2024freeguide,
  title={Free$^2$Guide: Gradient-Free Path Integral Control for Enhancing Text-to-Video Generation with Large Vision-Language Models},
  author={Kim, Jaemin and Kim, Bryan S. and Ye, Jong Chul},
  year={2024}, note={arXiv:2411.17041}, url={https://arxiv.org/abs/2411.17041}
}

@inproceedings{kim2026lidar,
  title={Lookahead Sample Reward Guidance for Test-Time Scaling of Diffusion Models},
  author={Kim, Yeongmin and Shin, Donghyeok and Na, Byeonghu and Park, Minsang and Kim, Richard Lee and Moon, Il-Chul},
  booktitle={Proceedings of the 43rd International Conference on Machine Learning},
  series={Proceedings of Machine Learning Research}, volume={306},
  pages={58969--58995}, year={2026},
  url={https://proceedings.mlr.press/v306/kim26bo.html}
}

@inproceedings{radford2021clip,
  title={Learning Transferable Visual Models From Natural Language Supervision},
  author={Radford, Alec and Kim, Jong Wook and Hallacy, Chris and Ramesh, Aditya and Goh, Gabriel and Agarwal, Sandhini and Sastry, Girish and Askell, Amanda and Mishkin, Pamela and Clark, Jack and Krueger, Gretchen and Sutskever, Ilya},
  booktitle={Proceedings of the 38th International Conference on Machine Learning},
  series={Proceedings of Machine Learning Research}, volume={139},
  pages={8748--8763}, year={2021}
}
\bibliographystyle{plainnat}

\newpage
\appendix

\section{Appendix}

\subsection{Implementation Details}
\label{app:implementation}
The iterative update is given in the main text. This appendix records the prediction conversions and solver-specific details needed to reproduce it. The submission will include the implementation.

\subsubsection{Prediction Parameterization}
For a variance-preserving noise-prediction model,
\begin{equation}
 \widehat x_0=\frac{x_t-\sqrt{1-\bar\alpha_t}\,\epsilon_\theta(x_t,t,c)}{\sqrt{\bar\alpha_t}},
 \qquad
 \epsilon^g=\epsilon^{\mathrm{base}}-\sqrt{\frac{\bar\alpha_t}{1-\bar\alpha_t}}\,o.
 \label{eq:epsilon}
\end{equation}
The second identity implements a clean offset $o$ at a fixed input. The base prediction may already include classifier-free guidance. For latent generation, offsets remain in clean latent space, while rewards are evaluated after decoding.

\subsubsection{EDM}
We use \texttt{edm-imagenet-64x64-cond-adm.pkl} with 18 Heun steps, $\sigma_{\min}=0.002$, $\sigma_{\max}=80$, schedule exponent 7, $S_{\mathrm{churn}}=40$, $S_{\min}=0.05$, $S_{\max}=50$, and $S_{\mathrm{noise}}=1.003$. The final step uses one prediction. States and offsets use float64 integration, with TensorFloat32 disabled.

Two offsets are reset at each outer step: one for the prediction at the churned state and one for the prediction at the Euler state. Candidates are ranked by the returned clean estimate. The same winning and losing candidate indices select the contrast for each prediction stage. After $K$ rounds, the final transition is recomputed with both offsets and the winning control. The second-stage model is reevaluated at its changed input. There is no offset normalization or model-prediction clipping; clipping is confined to reward preprocessing. We follow ~\citet{ramesh2025trajectory} and for remaining details, look at the attached code.

\subsubsection{Stable Diffusion}
We use Stable Diffusion v1.5, with fp16 weights, 50 DDIM steps \citep{song2021ddim}, DDIM stochasticity $\eta_{\mathrm{DDIM}}=1$, and classifier-free guidance scale 7.5. Clean offsets accumulate in fp32 and are cast to the UNet prediction dtype after Equation~\eqref{eq:epsilon}.

The current-state noise prediction is shared across candidates. Each round uses the current offset to construct candidate next states, evaluates their clean lookahead predictions, and adds the offset to those predictions before decoding and ranking. The best--worst contrast updates the offset for the next round and final transition. We preserve the source implementation's lookahead convention: the candidate has undergone a scheduler transition, but the lookahead denoiser receives timestep argument $t$. Local proposals use a uniform random radius. Random draws that do not affect the returned clean estimate are retained to preserve the baseline random stream at $s=1$. The recorded count is 4,050 guided UNet prediction evaluations per image and 4,001 VAE decodes. Each classifier-free-guided prediction evaluates two branches, giving 8,100 branch-level denoiser sample evaluations. Batch size changes throughput, not the candidate or round budget.

\subsection{Composing \method\ with Sampling Demons}
\label{app:demons}

Unlike winner-selection search, Tanh Sampling Demons~\citep{yeh2025training} assigns signed reward-dependent weights to candidate noises and projects their sum to a fixed radius. Because \method\ instead constructs an extrema-based clean-prediction offset that shifts the denoising drift, the two mechanisms act on different quantities and are directly composable.

We reproduce native Tanh Demons on Stable Diffusion v1.5 using its ODE-lookahead implementation ($4{,}050$ CFG-guided UNet evaluations, $261$ VAE decodes, and $261$ reward calls) optimizing ImageReward, and add \method\ (validation-selected $s = 1.1$; $s = 1.0$ recovers native Demons) to its existing final-update prediction using the already-scored lookahead endpoints. As shown in Table~\ref{tab:demons}, adding \method\ raises ImageReward from $1.5234$ to $1.5653$ ($+0.0418$, positive in all $3/3$ repetitions) at zero additional NFE, VAE, or reward evaluations, while keeping held-out PickScore ($21.5378$ vs.\ $21.5364$) and CLIP-B/32 ($0.31064$ vs.\ $0.30884$) on par.

\begin{table}[h]
\centering
\caption{Stable Diffusion v1.5 ImageReward optimization ($4{,}050$ NFE). Adding \method\ to native Tanh Demons improves ImageReward at zero extra NFE, VAE, or reward calls.}
\label{tab:demons}
\begin{tabular}{lccc}
\toprule
Method & NFE & Reward / VAE calls & ImageReward $\uparrow$ \\
\midrule
$\epsilon$-greedy ($N=8, K=10$) & 4,050 & 4,001 / 4,001 & $1.2677 \pm 0.0425$ \\
\method\ on $\epsilon$-greedy ($N=8, K=10, s=1.1$) & 4,050 & 4,001 / 4,001 & $1.3264 \pm 0.0609$ \\
Native Sampling Demons & 4,050 & 261 / 261 & $1.5234 \pm 0.0174$ \\
Native Sampling Demons + \method\ ($s=1.1$) & 4,050 & 261 / 261 & $\mathbf{1.5653 \pm 0.0057}$ \\
\bottomrule
\end{tabular}
\end{table}

\subsection{Proofs}
\label{app:proofs}
\subsubsection{Proof of Proposition~\ref{prop:local}}
The smoothness inequalities at $u^+$ give
\begin{align*}
 f(u^-)&\leq f(u^+)-\langle\nabla f(u^+),v\rangle+\frac L2\norm{v}^2,\\
 f(u^++\eta v)-f(u^+)&\geq\eta\langle\nabla f(u^+),v\rangle-\frac L2\eta^2\norm{v}^2.
\end{align*}
The first implies $\langle\nabla f(u^+),v\rangle\geq\Delta-L\norm{v}^2/2$. Substitution proves Equation~\eqref{eq:localbound}. For $\eta=s-1>0$, positivity requires $\Delta>Ls\norm{v}^2/2$. If $f$ is affine, the gain is exactly $\eta\Delta$; if $v=0$, the update vanishes.

Ranking alone is insufficient: for $f(u)=-(u-1)^2$, $u^-=0$, and $u^+=1$, every $s>1$ gives $f(u_s)=-(s-1)^2<f(u^+)=0$. The certified interval is empty for this example.

\subsubsection{Proof of Proposition~\ref{prop:gaussian}}
Let $e=a/\norm{a}$ and write $Z_i=G_i e+W_i$, with $G_i\sim\mathcal N(0,1)$ and $W_i\in e^\perp$. The $W_i$ are centered and independent of all $G_j$. Ranking depends only on $G_i$, so the selected perpendicular components have conditional mean zero. Gaussian symmetry gives
\[
 \E[U^+]=\mu+\tau m_Ne,\qquad
 \E[U^-]=\mu-\tau m_Ne.
\]
Subtracting yields Equation~\eqref{eq:direction}. Since $f$ is affine,
\[
 \E[f(U_s)-f(U^+)]=(s-1)a^\top\E[U^+-U^-]
 =2(s-1)\tau m_N\norm{a}.
\]
For $N\geq2$, $m_N>0$: the maximum exceeds the sample mean almost surely and the latter has expectation zero. Ties have probability zero.

\subsubsection{Proof of Theorem~\ref{thm:trajectory}}
The assumptions imply, at each state and context,
\begin{align*}
 Q_j^b(x,\widetilde u_g)-Q_j^b(x,u_b)
 &\geq f_j(x,\widetilde u_g)-f_j(x,u_b)-2\delta_j\\
 &\geq \rho_j(x,C)-\varepsilon_j-2\delta_j.
\end{align*}
Let $V_j^b$ be the baseline value and $V_H^b(x)=R(x,c)$. Averaging over the shared context law gives $\E_C[Q_j^b(x,u_b(x,C))]=V_j^b(x)$. By the transition definition,
\[
 \E_{\pi_g}[V_{j+1}^b(X_{j+1})-V_j^b(X_j)\mid X_j=x]
 =\E_C[Q_j^b(x,\widetilde u_g)-Q_j^b(x,u_b)].
\]
Summing over $j$ along the guided trajectory telescopes to $J(\pi_g)-J(\pi_b)$, using the common initial distribution. Substituting the preceding inequality proves Equation~\eqref{eq:terminal}.


\end{document}